\documentclass{article}
\usepackage[dblblindworkshop, final]{neurips_2026}
\workshoptitle{EvoRobust: Self-Evolving Diversity-Driven Search for Robust AI Systems}

\usepackage[utf8]{inputenc}
\usepackage[T1]{fontenc}
\usepackage{amsmath,amssymb}
\usepackage{booktabs}
\usepackage{microtype}
\usepackage{graphicx}
\usepackage{array}
\usepackage{float}
\usepackage{url}
\usepackage{hyperref}
\hypersetup{colorlinks=true,citecolor=blue,linkcolor=blue,urlcolor=blue}

\newcommand{\Bzero}{B_0}
\newcommand{\mzero}{m_0}
\newcommand{\linf}{\lVert\Delta z\rVert_\infty}
\newcommand{\etae}{\eta_e}
\newcommand{\failx}{Margin+FailExpand}

\title{Execution Fragility in LLM Inference:\\
Margin--Displacement Geometry and Strong Baselines\\
for Diversity-Driven Robustness Search}

\author{%
  Kailash Talreja \\
  Independent Researcher \\
  \texttt{kailashntalreja@gmail.com} \\
  \And
  Satyam Kumar \\
  Independent Researcher \\
  \texttt{satyamkumar9742@gmail.com} \\
  \AND
  Anjali Vats \\
  Independent Researcher \\
  \texttt{anjalivats2207@gmail.com} \\
  \And
  Saurabh Jha \\
  Independent Researcher \\
  \texttt{saurabh.jha21@gmail.com} \\
}

\begin{document}
\maketitle

\begin{abstract}
Execution-only changes can alter greedy LLM decisions even when model weights and the logical prefix are fixed. We use margin--displacement geometry as an organizing framework: a competitor can replace the reference winner only when its execution-induced relative shift clears its reference gap; empirically, low reference margin localizes where this happens in our workloads. Across 168 parent prompts, only 37 unique parents exhibit an observed positive-reference-margin flip. A discovery-derived raw screen retains 5.9--11.2\% of evaluated pairs while containing every observed flip, but clean held-out, unseen-prompt, and cross-family conditions already contain all flips at half that threshold, so we do not treat the raw constant as transferable. Decision-directed displacement $\etae$ alone is less predictive than margin on matched diagnostics, and the necessary-condition indicator $\etae\geq\mzero$ has perfect recall but low precision, confirming that the elementary geometry is permissive rather than a new predictive law. Search results lead to a second finding: after the first observed flip for a state, simply expanding its remaining execution variants matches BC-QD on discovery and has higher AUC on all five out-of-sample matrices. This is a deliberately narrow, single-token A100 study (models $\leq1.7$B; eleven framework-level regimes), but it yields a useful evaluation rule for diversity-driven robustness search: control for susceptibility and adaptive within-state exploitation before crediting diversity pressure.
\end{abstract}

\section{Introduction}
Every LLM response is produced by a physical numerical program. Floating-point arithmetic is non-associative \citep{goldberg1991}; batching, kernel selection, and precision can change greedy outputs \citep{yuan2025}. Recent batch-invariance work identifies batch-dependent reduction schedules as an important systems source and demonstrates deterministic inference with batch-invariant kernels \citep{he2025nondeterminism}; scheduling/verification approaches pursue the same goal without requiring every fast-path kernel to be invariant \citep{gond2026llm42}. We study a complementary question: \emph{where} execution-sensitive states occur and \emph{how} robustness search should allocate an expensive test budget.

The execution space is heterogeneous---context, token shape, batch geometry, attention implementation, model, and precision---so quality-diversity (QD) search is a natural candidate for organizing diverse failures \citep{mouret2015,pugh2016}. Similar motivations appear in diverse red teaming \citep{samvelyan2024rainbow}, neural testing \citep{odena2019}, and failure-landscape mapping \citep{munshi2026manifold}. Our initial hypothesis that adaptive QD would outperform scalar search was falsified: reference-margin ranking was much stronger than unrestricted QD. This changed the scientific question from ``does QD win?'' to two stricter ones: \emph{what geometric structure localizes execution fragility, and what advantage remains for diversity search after a strong adaptive exploitation baseline uses that structure?}

Our answer is deliberately scoped. The margin/displacement inequality is elementary; the empirical findings are that low margin sharply localizes failures across independent prompt/model conditions, that the raw threshold is conservative and non-portable, and that within-state failure clustering explains most of the search-efficiency gain previously attributed to QD. We also report tie-aware outcomes, parent-level effective sample sizes, same-configuration repeatability, and full-budget trajectories rather than a selected operating point.

\section{Geometry and Search Policies}
\paragraph{Tie-aware reference-relative fragility.}
Fix a physical reference $\Bzero=(M,\tau,H,p,R,K,C,B)$ specifying model/tokenizer, hardware, precision, runtime, kernel semantics, cache representation, and canonical batching/padding. Let $w$ be the token selected by a fixed deterministic tie rule and define $g_j=z_w^{\Bzero}-z_j^{\Bzero}$, with $\mzero=\min_{j\neq w}g_j>0$. Alternative execution $e$ receives the same logical prefix and induces $\delta_j=z_j^e-z_j^{\Bzero}$. If it selects competitor $j\neq w$, then
\begin{equation}
\delta_j-\delta_w\geq g_j. \label{eq:exact}
\end{equation}
Equality covers an exact alternative tie resolved toward $j$. Consequently every observed flip obeys the loose necessary conditions
\begin{equation}
2\linf\geq\mzero, \qquad
\etae\equiv\max_{j\neq w}(\delta_j-\delta_w)\geq\mzero. \label{eq:bounds}
\end{equation}
The extrema in $\etae$ and $\mzero$ need not refer to the same token, so $\etae/\mzero\geq1$ is \emph{not} sufficient for a flip. This matters empirically: 152/195 observed positive-margin flips (78.0\%) are exact alternative ties; only 43 exhibit strict alternative superiority.

\paragraph{Search policies.}
An initial 1,000-query Qwen3-0.6B/BF16 run suggested $0<\mzero\leq0.25$. We froze this historical screen before completing the discovery matrix and before held-out, unseen-prompt, new-scale, new-precision, and cross-family runs. Search is outcome-hidden: metadata are visible, but outcomes appear only after a query. We compare state-major/breadth-first margin, boundary-uniform, boundary MAP-Elites, BC-QD, and \failx{}. \failx{} starts breadth-first over low-margin states and moves all remaining variants of a state to the front after its first observed flip. BC-QD combines full-cell coverage, observed-failure novelty, and state/boundary exploitation. An \emph{execution-failure signature} is the operational tuple (context bin, perturbation family, shape regime, flip class, global-delta bin), not a causal mechanism.

\section{Experimental Design}
We evaluate Qwen3-0.6B/1.7B \citep{yang2025qwen3} and independent-family SmolLM2-1.7B \citep{allal2025smollm2} on NVIDIA A100-SXM4-80GB. Natural chained contexts come from GSM8K, MATH-500, HumanEval, and MBPP \citep{cobbe2021,hendrycks2021,lightman2024,chen2021humaneval,austin2021}. Prefix lengths are 64/128/256/512/768/1024. Eleven alternatives cover packed SDPA auto/math/flash, packed eager attention, cached chunks 2/4/8/16/32, and identical-prefix batches 2/4; the serial cached reference uses SDPA-auto, deterministic algorithms, and TF32 disabled.

\begin{figure}[t]
\centering
\includegraphics[width=\linewidth]{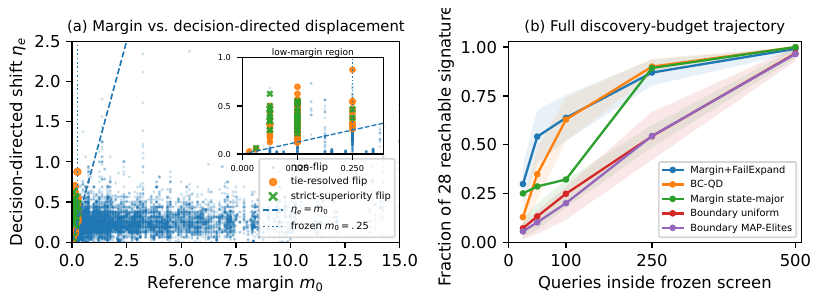}
\caption{\textbf{Geometry and search.} (a) Matched/enriched full-logit diagnostics pooled across six conditions. Tie-resolved and strict-superiority flips are distinguished; the inset resolves the low-margin mass. The line $\etae=\mzero$ is necessary but not sufficient. (b) Complete Qwen3-0.6B/BF16 discovery trajectory, normalized by the 28 reachable operational signatures. \failx{} leads at small budgets; BC-QD catches up only as the finite screened pool approaches exhaustion.}
\label{fig:main}
\end{figure}

\begin{table}[t]
\centering
\caption{Matched enriched diagnostic AUCs. $A_{-m}$ uses negative reference margin. $A_\eta$ is the reviewer-critical fair comparison; $A_{\eta/m}$ is explanatory but includes margin in the denominator.}
\label{tab:diag}
\scriptsize
\begin{tabular}{lrrrr}
\toprule
Condition & $A_{-m}$ & $A_\eta$ & $A_{\eta/m}$ & Flips / fragile parents \\
\midrule
Qwen0.6 discovery & .982 & .736 & .987 & 39 / 11 \\
Qwen0.6 held-out & .974 & .715 & .986 & 22 / 5 \\
Qwen0.6 unseen & .857 & .702 & .894 & 37 / 6 \\
Qwen1.7 BF16 & .824 & .808 & .925 & 18 / 8 \\
Qwen0.6 FP16 & .955 & .879 & .987 & 5 / 2 \\
SmolLM2-1.7B & .981 & .590 & .977 & 74 / 11 \\
\bottomrule
\end{tabular}
\end{table}

The six condition-specific matrices contain 26,136 evaluations but reuse logical states across model/precision conditions: the underlying pool is 1,008 prompt-position loci from 168 unique parents. The primary evidence is therefore parent/state level, not pair-count independence. Seventeen explicit same-configuration reference repeats spanning the reported stages produced zero top-1 disagreements, bitwise-identical widened logits, and maximum absolute difference 0. Search uses common screened pools and budgets 25/50/100/250/500. If $R$ signatures are reachable and $S_t$ have been found after query $t$, normalized search AUC is the unit-spaced trapezoidal mean of $S_t/R$ from query 0 through the terminal budget. ``$\pm$'' denotes SD over policy seeds. Seed tests measure policy stochasticity on a fixed matrix; they are not workload-level confidence intervals.

\section{Results}
\paragraph{Low margin localizes failures, but $0.25$ is not a law.}
The 195 pair-level flips reduce to 42 unique fragile state IDs and 37 unique fragile parent IDs after deduplicating reused discovery prompts. The frozen screen excludes 88.8--94.1\% of pairs while containing every observed flip. However, the discovery matrix is the condition that generated the hypothesis: the clean Qwen0.6 held-out, unseen-prompt, and SmolLM2 conditions already contain every flip at $\mzero\leq0.125$; only discovery and fresh Qwen1.7 require $0.25$, while FP16 needs only $0.05$. Zero flips above $0.25$ imply pair-level rule-of-three 95\% upper bounds of 0.066--0.186\% across the six conditions (Supplement), not proof of zero risk.

The concentration is not merely global noise amplitude. In BF16, 99.6--100\% of pairs satisfy $2\linf>0.25$, and $\linf$ reaches 4.43. On matched enriched diagnostics (Table~\ref{tab:diag}), $\etae$ alone is consistently weaker than reference margin, while $\etae/\mzero$ is strongest or competitive. The binary necessary-condition indicator $\mathbb{1}[\etae\geq\mzero]$ has 100\% recall but only 13.6--28.0\% precision, reinforcing that Eq.~\eqref{eq:bounds} is permissive rather than predictive. Because $\etae$ requires the alternative logits, all displacement AUCs are retrospective explanatory diagnostics, not pre-execution screens.

\paragraph{A stronger adaptive baseline overturns the QD-superiority attribution.}
Table~\ref{tab:search} reports normalized AUC as a percentage of the reachable signature set averaged over the full query trace. We omit FP16 from the main policy ranking because it has only $R=5$ reachable signatures; its ordering is too discrete to compare on the same footing (Supplement). On discovery, \failx{} and BC-QD differ by only 0.5 percentage points; the matched-seed Wilcoxon test detects no difference ($\Delta=-0.14$ raw signatures, $p=.90$), which is \emph{not} an equivalence claim. \failx{} has higher AUC on all four non-FP16 out-of-sample matrices shown. Importantly, the signature metric itself shares context/family/shape dimensions with the BC-QD behavior descriptor and is therefore, if anything, structurally favorable to BC-QD; the simpler adaptive baseline still wins out of sample.

\begin{table}[t]
\centering
\caption{Normalized execution-failure-signature AUC (\% of reachable repertoire over the trace). FP16 ($R=5$) is relegated to the supplement as a sparse sensitivity condition.}
\label{tab:search}
\scriptsize
\begin{tabular}{lrrrrr}
\toprule
Condition & $R$ & Margin & \failx{} & BC-QD & MAP-E \\
\midrule
Qwen0.6 discovery & 28 & 72.1 & \textbf{78.9} & 78.4 & 51.2 \\
Qwen0.6 held-out & 20 & 67.7 & \textbf{83.2} & 68.8 & 47.8 \\
Qwen0.6 unseen & 29 & 71.3 & \textbf{85.7} & 78.7 & 52.5 \\
Qwen1.7 BF16 & 18 & 61.5 & \textbf{66.2} & 61.0 & 51.6 \\
SmolLM2-1.7B & 50 & 76.8 & \textbf{86.6} & 76.1 & 49.3 \\
\bottomrule
\end{tabular}
\end{table}

Ablations identify state/boundary exploitation as the dominant BC-QD ingredient: removing it lowers raw signature AUC from 21.96 to 17.62 on discovery and from 22.82 to 16.58 on unseen prompts, whereas removing coverage or novelty changes AUC by less than 0.6. Full BC-QD does beat boundary-only, but this does not isolate a causal benefit of coverage or novelty. We therefore make no strong residual-diversity attribution. On the 43 strict-superiority (non-tie) flips, localization still holds but a post-hoc five-seed replay gives mixed policy ordering; our search conclusion is explicitly about deterministic greedy-output changes, including ties.

\section{Discussion and Conclusion}
The exact geometry is simple: an execution-induced relative shift must overcome the relevant competitor gap. The discoveries are empirical: low reference margin localizes failures in these regimes, same-config repeats are bit-stable, and failure-triggered within-state expansion is a stronger control than non-adaptive QD baselines. The raw $0.25$ threshold is historical and non-portable; a probability-, logit-scale-, or ULP-normalized screen is a natural next test. The tie mass is also a numerical clue, not a solved mechanism: argmax is performed after exact BF16/FP16-to-FP32 widening, so storage does not create the ties, but a higher-precision output-head rerun would be needed to localize their origin.

The study is single-token and framework-level. Prior batch-invariance work shows that local batch-dependent differences can branch full greedy completions \citep{he2025nondeterminism}, but we do not yet measure whether our GSM8K/HumanEval flips change final answers. Nor do our eleven Hugging-Face-level regimes cover continuous batching, paged attention, tensor parallelism, or FP8. Thus the practical contribution today is offline qualification: the repertoire can seed regression suites and prioritize kernels/states for stronger checks. Future work should test a serving-observable margin, ULP-normalized susceptibility, full-answer propagation, and production vLLM-style execution. The broader EvoRobust lesson is already clear: before crediting diversity-driven search, first control for low-dimensional susceptibility and strong adaptive exploitation.

\clearpage
\appendix
\small
\section*{Supplementary Material}

\section{Exact Contract, Splits, and Repeatability}
\paragraph{Reference and alternatives.}
\begingroup\sloppy 
The physical reference receives the same logical token prefix as every alternative; batch size one; serial one-token cached autoregressive execution; Hugging Face \texttt{attn\_implementation=sdpa}; PyTorch SDPA backend \texttt{auto}; deterministic algorithms enabled; TF32 matmul disabled. Qwen3-0.6B resolves to commit \texttt{c1899de289a04d12100db370d81485cdf75e47ca}, Qwen3-1.7B to \texttt{70d244cc86ccca08cf5af4e1e306ecf908b1ad5e}, and SmolLM2-1.7B to \texttt{effd688a12921b4cc83e3312b6feb579f70f9c71}. PyTorch 2.14.0+cu130 and Transformers 5.17.0 are used. Alternatives are packed SDPA-auto/math/flash, packed eager attention, cached chunks 2/4/8/16/32, and identical-prefix batches 2/4.\par
\endgroup

\paragraph{Splits.}
The initial public-data draw contains 32 parents per source (128 total) and is deterministically split with seed 20260911 into 76 discovery, 24 development, and 28 held-out parents; no parent ID crosses a split. ``Held-out'' therefore means a disjoint split of the original draw. ``Unseen prompts'' are a second independently selected set of 64 parents (16/source; seed 20260912), excluded if either parent ID or exact prompt text appears in the original draw. Each parent contributes the six configured prefix checkpoints when long enough.

\paragraph{Same-configuration floor.}
Across 17 explicit reference repeatability checks spanning the reported stages, the same serial reference was executed twice on the same logical state. There were 0 top-1 disagreements and 0 bitwise-logit disagreements after exact widening to FP32; the maximum absolute difference was 0. These checks establish a measured run-to-run floor for the reference configuration, not invariance to untested software/hardware changes.

\paragraph{Chronology.}
The initial 1,000-query Qwen3-0.6B/BF16 study covered only part of the finite 5,016-pair discovery design. Its low-margin concentration motivated the raw $0<\mzero\leq0.25$ screen, which was frozen before the remaining discovery pairs, exhaustive held-out, unseen-prompt, fresh Qwen3-1.7B, FP16, and SmolLM2-1.7B runs. The discovery condition is therefore hypothesis-generating rather than confirmatory.

\section{Tie Contract, Screen Denominators, and Zero-Count Bounds}
The models are loaded in BF16 (or FP16 for the precision condition). The framework returns output logits in the model's output dtype; before caching/argmax they are widened with \texttt{.float()} to FP32. BF16/FP16-to-FP32 widening is exact, so this step cannot create equality that was absent in the source tensor. The alternative winner is selected with NumPy \texttt{argmax}; for exact equal maxima this deterministically selects the lowest token index. Reference margins are positive, so the reference winner itself is unique.

\begin{table}[H]
\centering
\caption{Frozen-screen denominators. Pair-level rule-of-three bounds are $3/n$ for zero observed flips above $0.25$ and should not be confused with parent-level uncertainty.}
\label{tab:screen}
\scriptsize
\begin{tabular}{lrrrrr}
\toprule
Condition & In pairs (\%) & In states/parents & Flip rate in & $>0.25$ zero count & 95\% UB \\
\midrule
Qwen0.6 discovery & 528 (10.5) & 48/37 & 7.39\% & 0/4323 & $<0.070\%$ \\
Qwen0.6 held-out & 187 (10.1) & 17/16 & 11.76\% & 0/1617 & $<0.186\%$ \\
Qwen0.6 unseen & 341 (8.1) & 31/25 & 10.85\% & 0/3762 & $<0.080\%$ \\
Qwen1.7 BF16 & 297 (5.9) & 27/24 & 6.06\% & 0/4576 & $<0.066\%$ \\
Qwen0.6 FP16 & 517 (10.3) & 47/36 & 0.97\% & 0/4455 & $<0.067\%$ \\
SmolLM2-1.7B & 561 (11.2) & 51/38 & 13.19\% & 0/4301 & $<0.070\%$ \\
\bottomrule
\end{tabular}
\end{table}

All 22 held-out, 37 unseen-prompt, and 74 SmolLM2 flips are already captured by $\mzero\leq0.125$, which retains 7.14\%, 3.91\%, and 5.92\% of their full pair pools respectively. Discovery captures 30/39 at $0.125$ and needs $0.25$ for all 39; Qwen1.7 similarly captures 12/18 at $0.125$ and needs $0.25$ for all 18. FP16's five flips lie at $\mzero\leq0.05$ (1.97\% of its pool). Thus $0.25$ is a conservative historical screen, not cross-model calibration.

Across conditions, tie-resolved / total flips are 32/39 (discovery), 13/22 (held-out), 34/37 (unseen), 11/18 (Qwen1.7), 4/5 (FP16), and 58/74 (SmolLM2), totaling 152/195. The strict-superiority subset therefore has 43 flips: 7, 9, 3, 7, 1, and 16 by condition. It remains entirely inside the frozen screen. A five-seed post-hoc search sensitivity on this sparse subset gives mixed policy ordering, so we do not claim that the primary search ranking transfers to strict logit crossings alone.

\section{Decision-Directed Diagnostics and Discretization Caveat}
\begin{table}[H]
\centering
\caption{Matched enriched full-logit diagnostics. $I_\eta$ is the binary necessary-condition indicator $\mathbb{1}[\etae\geq\mzero]$. Recall is 1.000 in every row by construction/measurement; low precision shows the condition is far from sufficient.}
\label{tab:diagfull}
\scriptsize
\begin{tabular}{lrrrrrr}
\toprule
Condition & $A_{-m}$ & $A_\eta$ & $A_{\eta/m}$ & $A_{I_\eta}$ & Prec.($I_\eta$) & $N$ \\
\midrule
Qwen0.6 discovery & .982 & .736 & .987 & .977 & .213 & 3,201 \\
Qwen0.6 held-out & .974 & .715 & .986 & .961 & .136 & 1,804 \\
Qwen0.6 unseen & .857 & .702 & .894 & .838 & .280 & 330 \\
Qwen1.7 BF16 & .824 & .808 & .925 & .828 & .140 & 341 \\
Qwen0.6 FP16 & .955 & .879 & .987 & .965 & .167 & 363 \\
SmolLM2-1.7B & .981 & .590 & .977 & .958 & .156 & 4,862 \\
\bottomrule
\end{tabular}
\end{table}

The reference-margin grids are visibly dtype dependent: the minimum positive observed margin is 0.0625 for Qwen0.6 BF16, 0.125 for Qwen1.7 BF16, 0.0625 for SmolLM2 BF16, and 0.015625 for Qwen0.6 FP16. This is consistent with a discretization contribution to the large tie mass, but these raw steps are \emph{not} ULP counts: exact ULP normalization depends on the exponent/magnitude of the original top logits. Those magnitudes and a higher-precision output-head rerun were not retained in the current matrices, so we do not fabricate a ULP result. A ULP-normalized tie audit is a priority follow-up.

\section{Search Reproducibility}
For a fixed screened pool, let $R$ be the total number of reachable execution-failure signatures and $S_t$ the cumulative number found after query $t$. Normalized AUC through budget $B$ is $B^{-1}\sum_{t=1}^{B}\frac{1}{2}[(S_{t-1}/R)+(S_t/R)]$, with $S_0=0$ and unit query spacing. All policies see the same pool; if the pool has fewer than 500 candidates, the full pool is terminal.

\paragraph{\failx{} pseudocode.}
Sort positive-margin states by $(\mzero,\text{prefix length},\text{state ID})$; randomize exact-margin ties and execution order. Traverse breadth-first (one execution per ranked state before widening). Maintain a FIFO priority queue. When a queried state produces its first flip, push every still-unseen execution of that state to the front in the pre-randomized execution order. Repeated pair queries are forbidden; unqueried outcomes are never inspected.

\paragraph{BC-QD pseudocode and parameters.}
The pool is the same frozen screen. Run 12 uniform warm-up queries. Thereafter choose among \{coverage, boundary, novelty\} with softmax coefficient $\beta=4$ applied to mean emitter credit over the most recent 32 uses. Rewards are 1.0 for a new execution-failure signature, 0.5 for a new failure signature, 0.1 for a duplicate flip, and 0.02 for a new non-failure descriptor cell. Coverage prefers least-occupied complete cells $(\mzero\text{-bin},\text{context-bin},\text{family},\text{shape})$. Novelty is computed only against already observed failures using execution family/shape, source/context, and margin/context novelty. Boundary exploitation prioritizes states with an observed flip or high previously observed $2\linf/\mzero$. Candidate sampling is from unseen pairs only; repeated pairs are rejected. There is no hidden elite-replacement oracle in the replay: queried rows enter history and occupancy counts; outcomes influence future choices only after observation.

\paragraph{Boundary MAP-Elites control.}
After the same 12-query warm-up, select a queried history row uniformly as a parent, form unseen candidates from the same state or parent prompt, and with probability 0.75 restrict to the parent's perturbation family when such candidates exist; sample uniformly from the resulting set. If empty, sample from the remaining screened pool.

\paragraph{Descriptor bins.}
Frozen edges are margin [.01,.05,.10,.25,.50,1,2], context [128,512,1024,2048,8192], and global-delta [.001,.01,.05,.10,.25,.50,1], with under/overflow bins. Flip class is \texttt{ref\_top2} when the alternative winner equals the reference runner-up, otherwise \texttt{other\_token}. The execution-failure signature removes the margin bin from the descriptor tuple.

\section{Full Search Trajectory, Sparse FP16, and Uncertainty}
\begin{table}[H]
\centering
\caption{Qwen3-0.6B/BF16 discovery: mean execution-failure signatures at every frozen budget. Stochastic entries are mean $\pm$ SD over 20 policy seeds.}
\label{tab:trajectory}
\small
\begin{tabular}{lrrrrr}
\toprule
Method & 25 & 50 & 100 & 250 & 500 \\
\midrule
State-major margin & 7.00 & 8.00 & 9.00 & 25.00 & 28.00 \\
\failx{} & 8.35 & 15.15 & 17.85 & 24.35 & 27.75 \\
BC-QD & 3.60 & 9.75 & 17.60 & 25.20 & 28.00 \\
Boundary-only & 3.70 & 6.00 & 8.75 & 21.65 & 27.80 \\
Boundary uniform & 2.00 & 3.70 & 6.95 & 15.20 & 27.10 \\
Boundary MAP-Elites & 1.55 & 2.85 & 5.60 & 15.25 & 27.00 \\
\bottomrule
\end{tabular}
\end{table}

At 100 queries, discovery BC-QD obtains $17.60\pm3.15$ signatures, $5.25\pm1.25$ fragile states, and $5.20\pm1.20$ fragile parents; boundary-only obtains $8.75\pm3.60$, $3.10\pm1.21$, and $3.00\pm1.03$. On unseen prompts the corresponding values are $21.90\pm2.59$, $4.85\pm0.75$, $4.85\pm0.75$ versus $11.10\pm4.83$, $2.10\pm0.97$, $2.10\pm0.97$. These comparisons show that the full adaptive package exceeds boundary-only, but no-coverage/no-novelty ablations move AUC only slightly, so they do not isolate which diversity ingredient causes the difference.

The FP16 search pool contains only five reachable signatures; normalized policy AUCs (Margin 96.8, \failx{} 76.2, BC-QD 56.4, uniform 47.4, MAP-Elites 53.4) are therefore coarse and are treated only as a sparse sensitivity result, not as evidence that one search policy generally dominates another.

Parent-prompt bootstrap establishes low-vs-high-margin failure-risk differences (95\% CIs: discovery [.032,.125], held-out [.017,.261], unseen [.034,.194], Qwen1.7 [.022,.108], SmolLM2 [.064,.211]); FP16 has only two fragile parents. We do \emph{not} have a parent-resampled confidence interval for the search-AUC difference in this run. The five observed out-of-sample matrices and seed-conditional Wilcoxon tests therefore support a repeated empirical pattern, not a population-level probability that \failx{} will beat BC-QD on arbitrary future workloads.

\section{Utility and Scope}
A 500-query replay costs about 1.83 s CPU for BC-QD and 0.54 s for \failx{} on Qwen0.6 discovery (2.05 s and 0.78 s on SmolLM2), while GPU reference construction and alternative execution take hundreds to thousands of seconds per partition. Efficiency therefore concerns ordering expensive alternative executions once reference margins are available, not end-to-end serving latency. The repertoire can seed regression suites, qualify kernels/backends, and prioritize states/execution families for stronger checking. Finite testing does not establish absence of failures.

All reported execution regimes are Hugging-Face-transformers-level on A100; continuous batching, paged attention, tensor parallelism, FP8, and serving-side dynamic scheduling are not measured. The paper is also single-token: full-answer propagation on GSM8K/HumanEval is unmeasured. Prior batch-invariance work demonstrates that local numerical divergences can propagate to different completions \citep{he2025nondeterminism}, which motivates but does not substitute for that experiment.

\end{document}